\documentclass{article}

\usepackage{microtype}
\usepackage{graphicx}
\usepackage{booktabs}
\usepackage{amsmath}
\usepackage{amssymb}
\usepackage{array}
\usepackage{xcolor}
\usepackage{xspace}
\usepackage{hyperref}

\definecolor{citecolor}{HTML}{0071BC}
\definecolor{linkcolor}{HTML}{1B5E20}
\hypersetup{
  colorlinks=true,
  citecolor=citecolor,
  linkcolor=linkcolor,
  urlcolor=citecolor,
}

\usepackage[preprint]{icml2027}

\renewcommand{\paragraph}[1]{\vspace{1.0mm}\noindent\textbf{#1}}

\newcommand{\fh}{Freehand\xspace}
\newcommand{\fhp}{Freehand-Pure\xspace}
\newcommand{\fhm}{Freehand+MLP\xspace}
\newcommand{\rg}{RetroGraft\xspace}
\newcommand{\aot}{AOT*\xspace}
\newcommand{\cc}{ChemCensor\xspace}
\newcommand{\ursa}{URSA\xspace}

\icmltitlerunning{The Bitter Lesson in Retrosynthesis}

\begin{document}

\twocolumn[
\icmltitle{The Bitter Lesson in Retrosynthesis:\\
Minimal Agent Shells vs.\ Specialized LLM Harnesses}

\begin{icmlauthorlist}
\icmlauthor{Alejandro Flores Sep\'{u}lveda}{unibe}
\icmlauthor{Jean-Louis Reymond}{unibe}
\end{icmlauthorlist}

\icmlaffiliation{unibe}{Department of Chemistry, Biochemistry and Pharmaceutical Sciences, University of Bern, Bern, Switzerland}
\icmlcorrespondingauthor{Alejandro Flores Sep\'{u}lveda}{alejandro.floressepulveda@unibe.ch}
\icmlcorrespondingauthor{Jean-Louis Reymond}{jean-louis.reymond@unibe.ch}

\icmlkeywords{Retrosynthesis, LLM Agents, Agent Harnesses, Scientific Planning, Evaluation}

\vskip 0.3in
]

\printAffiliationsAndNotice{}

\begin{abstract}
In AI, general methods that scale with compute overtake hand-coded rules, a pattern known as the Bitter Lesson.
For language-model agents, this suggests that minimal shells with basic tools may overtake specialized software harnesses as models improve.
We test this in retrosynthesis, planning chemical syntheses backwards from a target molecule to purchasable starting materials, where a model has no fast local check for whether a reaction works.
We compare \fh, a minimal shell with Python, RDKit and stock lookup, and \fhm, which adds a single-step reaction predictor, against zero-tool prompting, classical search and two specialized harnesses, AND-OR Tree Search (\aot) and template-guided route repair (\rg).
We evaluate all planners on \ursa-expert-2026 (100 novel, unsynthesized drug-like molecules with no published routes) and compare both \fh variants, \rg and classical search on 100 known compounds.
We score routes after planning and check selected first routes with two independent forward reaction predictors.
On novel targets, both \fh variants beat \aot by 16 to 29 percentage points on plausible first routes (\texttt{Solv-2@1}) with GPT-6.1 Sol and GPT-6.3 Astra at about one quarter of \aot's estimated API cost.
Both score at least as high as \rg with shorter routes and, in most comparisons, preserve stereochemistry better and score higher on forward checks.
On known compounds, \fhm beats \rg by 16 points on Sol and 18 on Astra.
On 10 of 100 novel targets, \aot discarded a passing Astra route for a failing one, while \rg's verifier accepted 89\% of failing \fh routes.
At medium reasoning effort, the strongest \fhm runs also match the best non-LLM synthesis planner, local RetroChimera-Retro* (26.0\% \texttt{Solv-2@1} and 44.7\% \texttt{@10}), and at high effort Astra \fhm reaches 32\% and 54\%.
\end{abstract}

\section{Introduction}
\label{sec:intro}

Recent language-model agents for organic synthesis planning rely on increasingly elaborate domain scaffolding.
Published systems wrap large language models (LLMs) inside explicit AND-OR search trees \citep{song2026aotstar}, evolutionary route populations \citep{wang2025llmsynplanner}, multi-model routers \citep{chang2026retrorchestrator}, structured graph memories \citep{zhu2026retroagent} and multi-scale template repair controllers \citep{liao2027retrograft}.
This design rests on the standard assumption that unconstrained language models hallucinate unavailable starting materials and implausible reactions and therefore require a chemistry-specific controller to keep search inside valid chemical space.

In software engineering and operating-system benchmarks, recent evidence pushes the other way.
Echoing the Bitter Lesson \citep{sutton2019bitter}, \citet{zeng2026freehand} showed that a minimal coding-agent shell (\fh) giving a model little more than a sandboxed bash loop can fall behind heavy harnesses on weaker models yet overtake them on frontier models.
Whether this reversal extends to scientific planning remains open.
Software engineering benchmarks provide a fast, exact local oracle because unit tests execute and return pass or fail signals inside the sandbox.
Retrosynthesis lacks an equivalent local check for chemical feasibility.
A model can verify molecular syntax and commercial stock in milliseconds, yet confirming whether a multi-step reaction sequence works selectively in a flask requires wet-lab synthesis or an external plausibility model.

\begin{figure*}[t]
\centering
\includegraphics[width=0.88\textwidth]{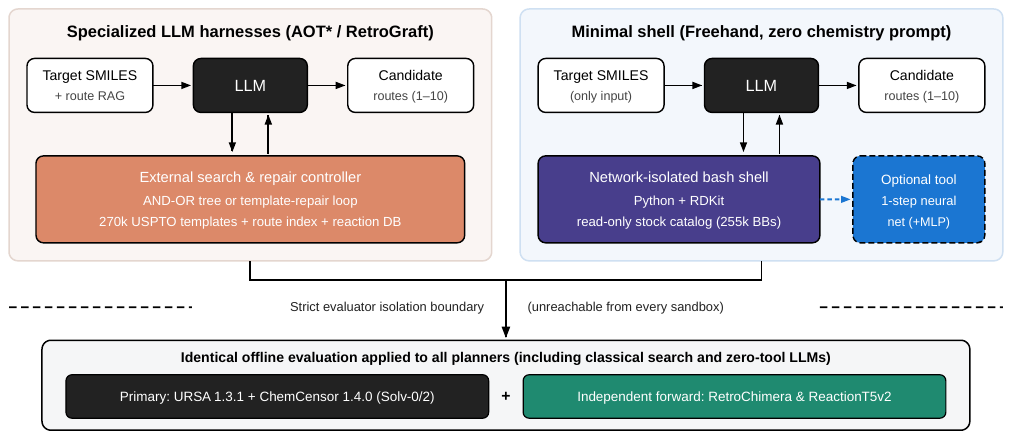}
\caption{\textbf{Planner architectures and shared post-planning evaluation.}
Top left shows specialized LLM harnesses (\aot and \rg), which embed the model in an external search or repair controller backed by 270k USPTO templates, route retrieval (RAG) and a reaction database.
Top right shows \fh, a network-isolated bash shell with Python, RDKit and read-only stock lookup (\fhp), plus one optional single-step multilayer perceptron reaction predictor (\fhm).
Bottom shows how we kept the evaluators separate from the planners. We scored all routes with \ursa and \cc and used two forward predictors to check selected first routes.}
\label{fig:arch}
\end{figure*}

We asked whether a simple shell can help a model plan a synthesis for a new molecule (Figure~\ref{fig:arch}). We adapted the \fh coding shell \citep{zeng2026freehand} in two ways.
With \fhp, the model can run Python and RDKit in a sandbox and check which starting materials it can buy. It receives no advice on how to plan a synthesis. With \fhm, it can also ask a multilayer perceptron (MLP) to suggest precursors for a single reaction. The predictor was trained on reactions from the United States Patent and Trademark Office (USPTO).
We compared the two shells with a model without tools, classical search (RetroChimera and AiZynthFinder) and two specialized harnesses. AND-OR Tree Search (\aot) builds a route one reaction at a time. \rg starts with a complete route and tries to repair it.
We tested all LLM planners on GPT-6-Luna, GPT-6.1 Sol and GPT-6.3 Astra. On Gemini 4 Neon we tested both \fh variants and \rg.
We tested all planners on \ursa-expert-2026. Its 100 targets resemble drug molecules, but the benchmark authors found none in public reaction datasets \citep{zagribelnyy2026chemcensor}. We also tested classical search, both \fh variants and native \rg on 100 known compounds (Section~\ref{sec:setup}).
Planners generate routes without access to the evaluators.
Our main measure is the fraction of targets for which the first route passes \cc (\texttt{Solv-2@1}). We also check selected first routes with two independent forward reaction predictors.

On the novel targets, both \fh variants beat \aot on Sol and Astra.
With just Python, RDKit and stock lookup, \fhp led by 16 to 24 points. Adding the single-step predictor raised the lead to 17 to 29 points. Both variants used about a quarter of \aot's estimated API spend.
Compared with native \rg, \fhm scored one point higher on Astra, 9 points higher on Neon and 13 points higher on Sol. On the known clinical candidates and agrochemicals, its lead grew to 16 points on Sol and 18 on Astra. Native \rg spent less per target.
On Sol and Astra, \fhm proposed shorter routes than \rg and more often preserved the configuration of stereocenters shared by reactants and products while achieving higher forward recovery.
The two harnesses made different mistakes. On Astra, \aot discarded a passing route and returned a failing one on 10 targets. In a separate check, \rg's verifier accepted 89\% of the failing first routes from \fh.
Among local planners, RetroChimera-Retro* achieved the highest mean coverage, with a passing route for 44.7\% of novel targets within ten routes.

\section{Evaluation Protocol and Planner Families}
\label{sec:setup}

\paragraph{Retrosynthesis planning.}
A retrosynthesis planner works backwards from the target molecule to starting materials that can be bought \citep{corey1969computer}. We give the planner the target structure as a SMILES string.
For a route to pass, every starting material must be in the catalog and every reaction must pass the plausibility checks below. We ask two questions for each target. Does the planner's first choice pass (\texttt{@1})? Does any of its first ten routes pass (\texttt{@10})?

\paragraph{Benchmarks and chemical scoring.}
Our primary benchmark is \ursa-expert-2026 \citep{zagribelnyy2026chemcensor,zagribelnyy2026ursa}, 100 previously unsynthesized drug-like targets evaluated against the official \ursa building-block catalog (255,436 canonical isomeric SMILES).
Although those SMILES were published in July 2026, none has a published synthesis route and every LLM planner receives identical anonymized SMILES under frozen model weights, so harness gaps reflect the planning setup rather than target exposure.
The 100 known compounds comprise 79 clinical candidates and 21 agrochemicals from Insilico Medicine's \ursa-drugs-clinicals-agrochemicals-2026 release. None appeared in \ursa-expert-2026 or the stock catalog. We tested all classical planners on these compounds and compared both \fh variants with native \rg on Sol and Astra (Table~\ref{tab:main}).

Submitted routes are scored after planning finishes with \ursa~1.3.1 \citep{zagribelnyy2026ursa} and \cc~1.4.0 \citep{zagribelnyy2026chemcensor} using the USPTO-full reaction precedent database.
\cc checks whether reported reactions share the proposed reaction center and support the functional groups present in the molecule.
A passing score provides evidence of plausibility, although the reaction may still fail in the laboratory.
We score each route in three stages. \texttt{Solv-0} requires a structurally consistent route with all starting materials in the stock catalog.
\texttt{Solv-1} also requires a precedent for the reaction center at every step.
\texttt{Solv-2} adds a check that the other functional groups in the molecule are compatible with each reaction.
We use \texttt{Solv-2@1} as the primary measure because every planner can nominate a first route. We also report whether any of the first ten routes passes (\texttt{Solv-2@10}).
The continuous score \texttt{CC*} averages step scores across the routes selected by \ursa at each cutoff. These range from 0 to 5, with 5 for an exact match. An empty run counts as a failure but contributes no steps to that average.

\begin{table}[t]
\caption{\textbf{Planner families and in-loop assets.} Only \fh uses a general bash sandbox. All tool-using planners query the exact same 255k-molecule \ursa building-block catalog and no planner can access \cc or the internet.}
\label{tab:arms}
\vskip 0.06in
\centering
\footnotesize
\renewcommand{\arraystretch}{1.12}
\resizebox{\columnwidth}{!}{%
\begin{tabular}{@{}lcccc@{}}
\toprule
Planner & Controller & Stock catalog & Reaction assets & Routes \\
\midrule
Zero-tool LLM & 10 prompts & None & None & 10 \\
\fhp & Bash sandbox & \ursa (CLI) & None & 1--10 \\
\fhm & Bash sandbox & \ursa (CLI) & 1-step neural net (MLP) & 1--10 \\
\aot & AND-OR tree & \ursa (built-in) & 270k templ.\ + RAG & 1--10 \\
\rg & Repair loop & \ursa (built-in) & 270k + RAG + DB & 1 \\
Classical search & MCTS / Retro* & \ursa (built-in) & Learned policy & 10 \\
\bottomrule
\end{tabular}}
\end{table}

\paragraph{Four planner families.}
We used the authors' published implementations of \fh, \aot and \rg, keeping the software versions fixed across experiments (Appendix~\ref{app:protocol}).
Table~\ref{tab:arms} summarizes the tools and databases available to each planner during planning, and Figure~\ref{fig:arch} illustrates the architectural differences between the specialized LLM planners and \fh:
\begin{itemize}\setlength{\itemsep}{2pt}\setlength{\parskip}{0pt}
\item \textbf{Zero-tool LLM:} Official \ursa ten-template prompting without tools or stock lookup \citep{zagribelnyy2026ursa}.
\item \textbf{Minimal shell (\fh, adapted from \citealp{zeng2026freehand}):} The unmodified \fh bash loop with its default system prompt (no chemistry instructions) and a short task prompt asking for up to 10 routes ordered best-first (Appendix~\ref{app:cases}). Each command runs in a network-isolated container with only Python, RDKit and read-only stock lookup (\fhp). \fhm adds one command-line single-step predictor (AiZynthFinder's USPTO multilayer perceptron; \citealp{genheden2020aizynthfinder}) that suggests candidate precursors for any queried intermediate, leaving all route choices to the language model (Appendix~\ref{app:protocol}).
\item \textbf{Specialized LLM harnesses.} Both \aot \citep{song2026aotstar} and \rg \citep{liao2027retrograft} use the same \ursa stock. To repair routes, \rg uses 270,000 USPTO reaction templates, route retrieval and a reaction database \citep{coley2019rdchiral}. We saved intermediate proposals from both planners for later analysis.
\item \textbf{Classical search.} We ran RetroChimera \citep{maziarz2026retrochimera} with MCTS (Pistachio and USPTO-FULL) and Retro* \citep{chen2020retrostar} (Pistachio) through Syntheseus \citep{maziarz2025syntheseus} on one RTX~4090, and ran AiZynthFinder \citep{genheden2020aizynthfinder} on CPU. Every search allowed up to 500 iterations, 300 seconds per target and 10 transformations. We ran three seeds for MCTS and added two seeds to the original Retro* run on each benchmark.
\end{itemize}

\paragraph{Models, spending limits and budget-equalized restarts.}
We record every LLM request and use the same retry rules for all planners.
Requests that fail because of connection or server problems are retried up to six times.
If a model returns an incorrectly formatted route or a run reaches its spending limit, we stop the run and score the routes already saved.
We report mean estimated API spend per target molecule (\texttt{\$/tgt}), computed from logged token counts at published pay-per-token list prices (Appendix~\ref{app:protocol}), alongside \$0 API cost for local classical search.
We fixed reasoning effort at medium for the main comparison of GPT-6-Luna, GPT-6.1 Sol, GPT-6.3 Astra and Gemini 4 Neon. On Neon we evaluated \fhp, \fhm and \rg. We also tested these three planners at low and high effort on Astra (Appendix~\ref{app:stats}).

We cap estimated spending per target to prevent planners from repeatedly attempting difficult molecules.
The per-target limits were \$0.15 for Luna, \$1.50 for Sol, \$2.50 for Neon and \$3.50 for Astra. We based them on each model's token prices (Appendix~\ref{app:protocol}).
Targets that reach these limits still count among the 100 molecules used to calculate success rates.
Standard \rg stops after finding one route and spends less per target than \fhm.
We gave \rg fresh attempts on Sol, Astra and Neon. We cycled through all 100 targets until total spending reached that of \fhm or we finished ten rounds. On Neon, each target had \$2.50 and 20 minutes across all attempts combined. Once a target reached either limit, we skipped it in later rounds.
\rg cannot rank routes across separate runs, so we retain the first run's route as its top prediction, leaving \texttt{@1} unchanged, while additional runs supply alternatives for \texttt{@10}.

\paragraph{Independent forward predictors and paired statistics.}
A forward predictor takes the proposed reactants and predicts the product. We used RetroChimera-forward (trained on Pistachio) and ReactionT5v2-forward \citep{sagawa2025reactiont5} after planning. We checked the first routes from the medium-effort LLM runs and Retro* seed 0 on the 100 novel targets. \texttt{Fwd @5} is the fraction of those targets for which the intended product appeared among the top five predictions at every step.
As an empirical reference on real multi-step syntheses, we evaluate both forward models on Hard190 (190 challenging literature routes; \citealp{chen2020retrostar}), where RetroChimera-forward recovers all steps in its top five predictions on 52.6\% of routes and ReactionT5v2-forward recovers 28.9\% (Appendix~\ref{app:forward}).

Because every planner is tested on the same 100 molecules of varying difficulty, we pair observations by target molecule rather than treating planners as unrelated groups.
We test binary pass or fail gaps with an exact two-sided McNemar test \citep{mcnemar1947note}, which examines only targets where the two planners disagree, and use paired sign-flip permutation tests for weak-to-strong interaction contrasts.
We report paired 95\% bootstrap confidence intervals (20,000 resamples of the 100 targets) and unadjusted two-sided $p$-values unless noted otherwise. As a sensitivity check, we also apply Holm--Bonferroni correction \citep{holm1979simple} across the six interaction tests in Table~\ref{tab:app_did}.

\section{Main Results: Minimal Shells vs.\ Harnesses and Classical Search}
\label{sec:results}

\begin{figure*}[t]
\centering
\includegraphics[width=0.87\textwidth]{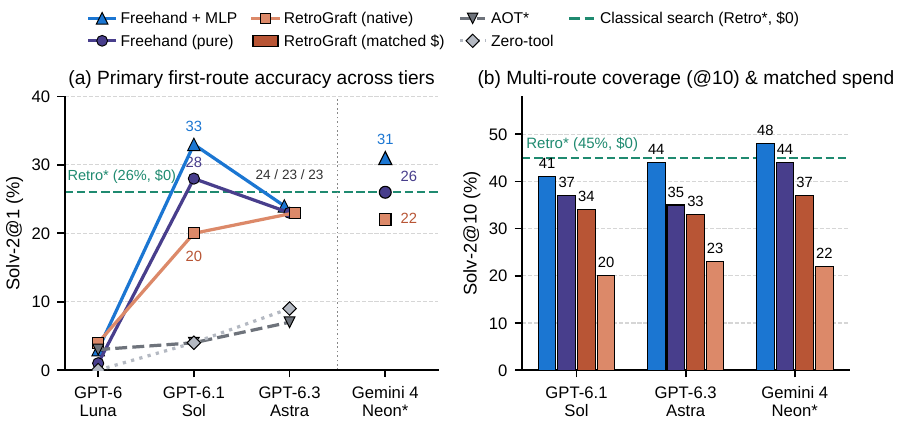}
\caption{\textbf{Minimal shells scale strongly from weak to capable models on \ursa-expert-2026 ($N=100$).}
(a) First-route plausibility (\texttt{Solv-2@1}). On Sol and Astra, both \fh variants beat zero-tool prompting and \aot. On Neon we tested only the two shells and \rg. The dashed line shows RetroChimera-Retro* (seed 0).
(b) Multi-route coverage (\texttt{Solv-2@10}) comparing \fh against native \rg, cost-matched \rg restarts and classical search. *Neon \fhm hit the \$2.50 cap on 52 targets (30 empty, scored as 0).}
\label{fig:crossover}
\end{figure*}

\paragraph{Minimal shells overtake zero-tool prompting and \aot as models scale.}
Table~\ref{tab:main} and Figure~\ref{fig:crossover}a show a sharp capability split across models.
On weak GPT-6-Luna, every planner sits near the floor (0--4\% \texttt{Solv-2@1}), while specialized harnesses still enforce stock termination far better than a bare shell (73--96\% vs.\ 21--26\% \texttt{Solv-0@1}).
Once capability rises to Sol and Astra, \fh reaches 100\% stock termination via local stock lookup and pulls decisively ahead of both zero-tool prompting and \aot.
On Sol, \fhm reaches 33\% \texttt{Solv-2@1} vs.\ 4\% for zero-tool and \aot; on Astra, it triples \aot (24\% vs.\ 7\%) and more than doubles zero-tool prompting (9\%; Appendix~\ref{app:stats}).
The order reversed for \fhp and \aot. On Luna, \fhp trailed \aot by 2 points. On Sol it led by 24 points and on Astra by 16 (Table~\ref{tab:app_did}). On Luna, \fhm and \aot both scored 3\%.

\begin{table*}[t]
\caption{\textbf{Main results on \ursa-expert-2026 ($N=100$ novel drug-like molecules) and known clinical candidates and agrochemicals ($N=100$).}
All LLM results use medium effort, and all 100 targets per set are scored offline with \cc. Rts is the mean number of routes submitted per target (including empty runs). Bold marks the best LLM score in each block. Classical \texttt{Solv-2} entries give the mean $\pm$ sample SD over three seeds, and Retro* forward scores use seed 0.}
\label{tab:main}
\vskip 0.04in
\centering
\footnotesize
\renewcommand{\arraystretch}{1.04}
\resizebox{\textwidth}{!}{%
\begin{tabular}{@{}lcccccccc@{}}
\toprule
 & \multicolumn{6}{c}{\ursa-expert-2026 ($N=100$)} & \multicolumn{2}{c}{Known compounds ($N=100$)} \\
\cmidrule(lr){2-7} \cmidrule(lr){8-9}
Model / System & \texttt{Solv-0@1} & \texttt{Solv-2@1} & \texttt{Solv-2@10} & Rts & \$/tgt & Fwd \texttt{@5} & \texttt{Solv-2@1} & \texttt{Solv-2@10} \\
\midrule
\multicolumn{9}{@{}l}{\textit{Classical search (\$0 API, local compute)}} \\
RetroChimera-Retro* (Pistachio, 3 seeds) & 100.0 & 26.0$\pm$0.0 & 44.7$\pm$0.6 & n/a & \$0.000 & 74.0 & 30.7$\pm$0.6 & 44.7$\pm$0.6 \\
RetroChimera-MCTS (Pistachio, 3 seeds) & 92.7 & 25.0$\pm$1.0 & 33.0$\pm$1.0 & n/a & \$0.000 & -- & 32.0$\pm$1.0 & 39.0$\pm$0.0 \\
RetroChimera-MCTS (USPTO, 3 seeds) & 97.3 & 20.0$\pm$1.0 & 38.0$\pm$1.0 & n/a & \$0.000 & -- & 28.7$\pm$0.6 & 37.7$\pm$0.6 \\
AiZynthFinder-MCTS (unfiltered, 3 seeds) & 68.7 & 17.7$\pm$0.6 & 28.3$\pm$0.6 & n/a & \$0.000 & -- & 24.7$\pm$0.6 & 35.0$\pm$0.0 \\
\midrule
\multicolumn{9}{@{}l}{\textit{Weak tier: GPT-6-Luna}} \\
Zero-tool LLM & 5.0 & 0.0 & 2.0 & 10.0 & \$0.007 & 19.0 & -- & -- \\
\aot (tree-search harness) & 73.0 & 3.0 & 3.0 & 0.9 & \$0.010 & 10.0 & -- & -- \\
\rg (native repair harness) & 96.0 & \textbf{4.0} & \textbf{4.0} & 1.0 & \$0.008 & 11.0 & -- & -- \\
\fhp (minimal shell) & 26.0 & 1.0 & 1.0 & 1.1 & \$0.002 & 21.0 & -- & -- \\
\fhm (minimal shell + MLP) & 21.0 & 3.0 & \textbf{4.0} & 1.6 & \$0.002 & 44.0 & -- & -- \\
\midrule
\multicolumn{9}{@{}l}{\textit{Mid-strong tier: GPT-6.1 Sol}} \\
Zero-tool LLM & 28.0 & 4.0 & 26.0 & 10.0 & \$0.233 & 35.0 & -- & -- \\
\aot (tree-search harness) & 81.0 & 4.0 & 7.0 & 1.3 & \$0.281 & 18.0 & -- & -- \\
\rg (native repair harness) & 100.0 & 20.0 & 20.0 & 1.0 & \$0.037 & 56.0 & 23.0 & 23.0 \\
\rg (cost-matched restarts) & 100.0 & 20.0 & 34.0 & 2.1 & \$0.072 & -- & -- & -- \\
\fhp (minimal shell) & 100.0 & 28.0 & 37.0 & 2.2 & \$0.073 & 54.0 & 30.0 & 36.0 \\
\fhm (minimal shell + MLP) & 100.0 & \textbf{33.0} & \textbf{41.0} & 2.4 & \$0.072 & \textbf{63.0} & \textbf{39.0} & \textbf{44.0} \\
\midrule
\multicolumn{9}{@{}l}{\textit{Frontier tier: GPT-6.3 Astra}} \\
Zero-tool LLM & 26.0 & 9.0 & 24.0 & 10.0 & \$0.602 & 20.0 & -- & -- \\
\aot (tree-search harness) & 87.0 & 7.0 & 9.0 & 1.5 & \$0.950 & 21.0 & -- & -- \\
\rg (native repair harness) & 100.0 & 23.0 & 23.0 & 1.0 & \$0.071 & 53.0 & 20.0 & 20.0 \\
\rg (cost-matched restarts) & 100.0 & 23.0 & 33.0 & 3.3 & \$0.244 & -- & -- & -- \\
\fhp (minimal shell) & 100.0 & 23.0 & 35.0 & 5.4 & \$0.235 & 71.0 & 33.0 & 42.0 \\
\fhm (minimal shell + MLP) & 100.0 & \textbf{24.0} & \textbf{44.0} & 6.2 & \$0.244 & \textbf{74.0} & \textbf{38.0} & \textbf{49.0} \\
\midrule
\multicolumn{9}{@{}l}{\textit{Frontier tier (second family): Gemini 4 Neon}} \\
\rg (native repair harness) & 100.0 & 22.0 & 22.0 & 1.0 & \$0.350 & 60.0 & -- & -- \\
\rg (cost-matched restarts) & 100.0 & 22.0 & 37.0 & 8.2 & \$2.307 & -- & -- & -- \\
\fhp (minimal shell)$^\dagger$ & 96.0 & 26.0 & 44.0 & 9.5 & \$1.777 & \textbf{66.0} & -- & -- \\
\fhm (minimal shell + MLP)$^\dagger$ & 70.0 & \textbf{31.0} & \textbf{48.0} & 6.9 & \$2.373 & 61.0 & -- & -- \\
\bottomrule
\end{tabular}}
\vskip 0.04in
\raggedright\scriptsize
Fwd \texttt{@5} measures whether RetroChimera-forward recovers every step of the first route (52.6\% on Hard190). Short routes can score well even when starting materials are unavailable. For known compounds, native \rg submitted one route per target and cost \$0.043 on Sol and \$0.111 on Astra. The two \fh variants cost \$0.069--\$0.076 on Sol and \$0.225--\$0.239 on Astra. $^\dagger$On Neon, 52 \fhm runs and 8 \fhp runs reached the spending limit. Of these, 30 and 4 returned no route, respectively.
\end{table*}

\paragraph{Why Astra scores lower than Sol at \texttt{@1} while solving more targets overall.}
On \ursa-expert-2026 \texttt{Solv-2@1}, frontier Astra scores lower than mid-strong Sol (24\% vs.\ 33\% on \fhm, $p=0.064$) even though Astra solves more targets in its top ten (\texttt{Solv-2@10} 44\% vs.\ 41\%), achieves higher forward recovery (74\% vs.\ 63\%) and leads at \texttt{@10} on the additional set (49\% vs.\ 44\%).
Because \fh can check stock locally but has no reaction verifier, all stock-terminated candidates look valid to the model, so finding a passing route and choosing which route to place first come apart.
Among targets with a passing route in the top ten, Astra ranked one first on 24 of 44 targets (54.5\%) compared with 33 of 41 (80.5\%) for Sol.
On the 20 targets where Astra missed at rank 1 and passed later, its first route still passed RetroChimera-forward top-5 recovery on 14 targets, yet averaged 6.15 steps compared with 4.50 steps for rank-1 passes, giving more steps where one \cc precedent or functional-group check can fail.
Astra also submitted more alternatives per target than Sol (6.2 vs.\ 2.4), and because model choice and route count varied together, we cannot separate the effect of choosing among more candidates from differences in how the two models rank routes (Section~\ref{sec:mechanism}).

\paragraph{How often did the first route pass with \rg?}
With native \rg, the first route passed for 4 of 100 novel targets on Luna and 20 to 23 on the three stronger models (Table~\ref{tab:main}).
On the novel targets, \fhm and native \rg scored 33\% and 20\% on Sol ($p=0.011$), 31\% and 22\% on Neon ($p=0.064$) and 24\% and 23\% on Astra ($p=1.000$).
On the 79 clinical candidates and 21 agrochemicals, \fhm led \rg by 16 points on Sol (39\% vs.\ 23\%, $p=0.0004$) and 18 points on Astra (38\% vs.\ 20\%, $p=0.0003$). Without the predictor, \fhp scored 30\% on Sol and 33\% on Astra. Native \rg cost less per target than either shell. Appendix~\ref{app:stats} also reports results pooled across all 200 targets.

\begin{figure*}[t]
\centering
\includegraphics[width=0.87\textwidth]{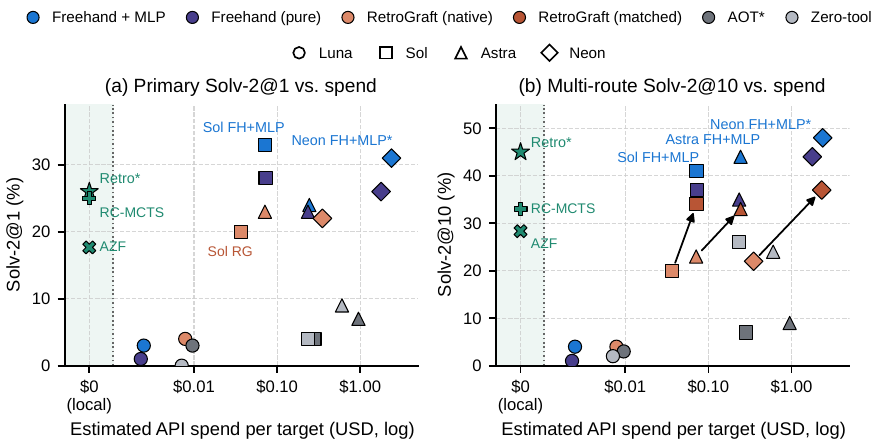}
\caption{\textbf{Accuracy vs.\ estimated API spend per target on \ursa-expert-2026.}
The left shaded column shows local classical planners at \$0 API cost (excluding local CPU and GPU time).
(a) On \texttt{Solv-2@1}, Sol \fhm (33\% at \$0.072) is the highest-accuracy LLM point while native \rg sits on the low-cost knee (\$0.037--\$0.071).
(b) On \texttt{Solv-2@10}, arrows trace native \rg to cost-matched restarts on Sol (\$0.072, 20\% $\to$ 34\%), Astra (\$0.244, 23\% $\to$ 33\%) and Neon (\$2.307, 22\% $\to$ 37\%). RetroChimera-Retro* (45\% at \$0 API) still dominates the zero-API corner.}
\label{fig:pareto}
\end{figure*}

\paragraph{Accounting for multiple attempts and spend on \texttt{@10}.}
With one route per target, \rg trailed \fhm by 21 to 26 points at \texttt{Solv-2@10}. Restarts raised \rg's coverage to 34\% on Sol, 33\% on Astra and 37\% on Neon (Figures~\ref{fig:crossover}b and~\ref{fig:pareto}b).
On Neon, 46 targets reached the time limit and 17 reached the spending limit. After ten rounds, \rg averaged 8.2 routes per target and spent \$230.70 in total, compared with \$237.27 for \fhm.
In this exploratory comparison, \fhp covered 3 more novel targets than restarted \rg on Sol, 2 more on Astra and 7 more on Neon. With the predictor, \fhm covered 7 more on Sol and 11 more on both Astra and Neon (Table~\ref{tab:app_stats}).

\paragraph{How the spending limit affected Neon.}
On Neon, \fhm proposed a passing first route for 31 of 100 novel targets and at least one passing route for 48. It reached the \$2.50 limit on 52 targets. In 30 of those runs it had yet to save a route, so we counted them as failures.
Of the 48 runs that finished within budget, 26 (54.2\%) passed on the first route (Appendix~\ref{app:neon}).

\paragraph{Classical search and reasoning effort.}
Across three seeds, local RetroChimera-Retro* averaged 26.0\% \texttt{Solv-2@1} and 44.7\% \texttt{Solv-2@10} on \ursa-expert-2026 without API calls, and 30.7\% and 44.7\% on the known compounds.
In the exploratory Astra sweep, raising \fhm effort from low to high increased \texttt{Solv-2@10} from 38\% to 54\% and estimated API cost per target from \$0.153 to \$0.805 (Appendix~\ref{app:stats}).

\section{Failure Modes, Route Quality and Independent Verification}
\label{sec:mechanism}

We examined the routes each planner kept and discarded. We also compared route length, stereochemistry and the products predicted for each step.

\begin{figure*}[t]
\centering
\includegraphics[width=0.87\textwidth]{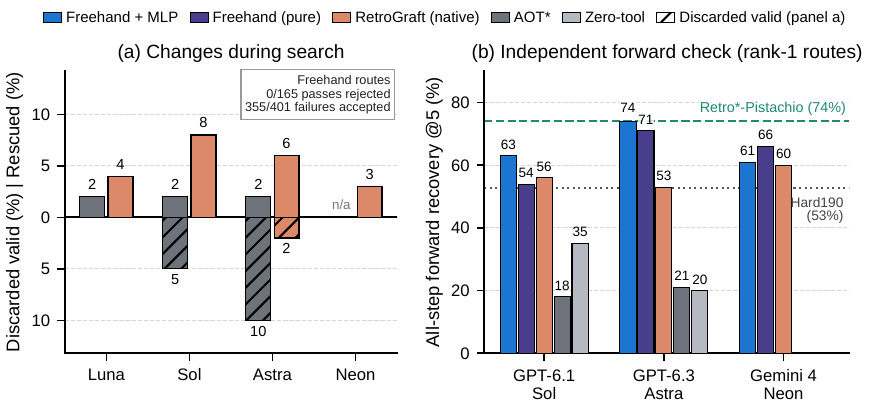}
\caption{\textbf{Intermediate search replay and independent forward verification on \ursa-expert-2026.}
(a) Post-planning scoring of every intermediate proposal saved in \aot and \rg. Bars above zero show failing first drafts rescued into passing \texttt{Solv-2} routes; hatched bars below zero show valid stock-terminated \texttt{Solv-2} proposals discarded by the harness, ending in failure. Inset applies \rg's 270k template verifier outside search to 566 capable \fh rank-1 routes, rejecting 0/165 valid routes while accepting 355/401 failing routes (89\%).
(b) Independent RetroChimera-forward all-step top-5 recovery on rank-1 routes, corroborating \fh's advantage without relying on \cc.}
\label{fig:mech}
\end{figure*}

\paragraph{Opposite failure modes: \aot discards valid routes while \rg accepts invalid ones.}
We scored each saved draft after planning (Figure~\ref{fig:mech}a). We counted a rescue when a failing first draft became a passing final route. We counted a discard when a planner rejected a passing route and returned one that failed.

\aot tries to match each reaction to a template. If it cannot find a match, it can rewrite the step using a similar template. That change can break later steps.
On Luna, Sol and Astra, \aot rescued two targets out of 100 on each model. It discarded passing routes on no targets on Luna, five on Sol and ten on Astra. It also reached the 20-minute limit on 27, 19 and 13 targets, respectively (Appendix~\ref{app:neon}).

\rg discarded passing routes on two Astra targets and none on the other models. Repairs accounted for 4 of its 4 successes on Luna, 8 of 20 on Sol, 6 of 23 on Astra and 3 of 22 on Neon.
To see what its verifier catches, we applied it separately to 566 first routes from the two \fh variants on Sol, Astra and Neon. It accepted all 165 routes that passed \cc and 355 of the 401 that failed (89\%). A draft can therefore pass this check and stop the repair process even when \cc flags a problem.

\paragraph{Structural side effects of leaf grafting: route length and stereochemistry.}
RDKit structural audits of rank-1 routes reveal a second general trade-off between whole-route planning and local repair (Appendix~\ref{app:economy}).
Across all structurally valid first routes on Sol, Astra and Neon, both \fh variants average 1.6 to 2.0 fewer steps than \rg (5.4 to 6.1 vs.\ 7.3 to 7.7 steps), although the gap narrows when restricted to passing routes (Table~\ref{tab:app_econ}).
Among stock-terminated routes, fewer steps reduce cumulative yield loss in the lab and leave fewer reactions where a plausibility check can fail.
\rg's repair loop patches unpurchasable leaves locally by grafting extra subtrees rather than redesigning the disconnection, which lengthens routes and occasionally drops chiral tags on grafted templates.
Both \fh variants therefore preserve more shared tetrahedral stereocenters than \rg on Sol (99.5 to 100.0\% vs.\ 96.6\%) and Astra (98.9 to 100.0\% vs.\ 94.9\%), avoiding stereochemical errors that would yield the wrong isomer or a mixture, whereas all three planners sit between 99.5\% and 100.0\% on Neon.

\paragraph{Independent forward verification rules out \cc bias.}
Scoring rank-1 routes after planning finishes with RetroChimera-forward (Pistachio) and ReactionT5v2-forward (Open Reaction Database) confirms that \fh's lead does not depend on \cc.
On RetroChimera-forward all-step top-5 recovery (53\% on Hard190 literature routes, Figure~\ref{fig:mech}b), \fh outperforms \rg, \aot and zero-tool prompting on every capable model, reaching 74\% on Astra \fhm vs.\ 53\% for \rg and 21\% for \aot.
Because RetroChimera-forward shares Pistachio training data with classical RetroChimera-Retro* (74\%), we also check neutral ReactionT5v2-forward (Appendix~\ref{app:forward}), where Astra \fhm leads both stock-terminated LLM harnesses and RetroChimera-Retro* (43\% vs.\ 29\%).

\begin{table}[t]
\caption{\textbf{Rank-1 failure-stage decomposition and top-1 ranking accuracy on \ursa-expert-2026 ($N=100$).}
Each row partitions all 100 targets into four mutually exclusive rank-1 outcomes: stock or syntax failure (\texttt{!S0}), reaction-center precedent failure (\texttt{S0\&!S1}), functional-group incompatibility (\texttt{S1\&!S2}) and passing (\texttt{S2@1}). The last column reports how often a planner ranks a passing route first when at least one passing route exists in its top 10 (\texttt{S2@1 / S2@10}).}
\label{tab:failures}
\vskip 0.06in
\centering
\scriptsize
\setlength{\tabcolsep}{3.5pt}
\resizebox{\columnwidth}{!}{%
\begin{tabular}{@{}lcccccc@{}}
\toprule
Model / Arm & \texttt{!S0} & \texttt{S0\&!S1} & \texttt{S1\&!S2} & \texttt{S2@1} & \texttt{S2@10} & Rank-1 hit \\
\midrule
Sol \fhp & 0 & 32 & 40 & 28 & 37 & 75.7\% \\
Sol \fhm & 0 & 23 & 44 & 33 & 41 & 80.5\% \\
Sol \rg (native) & 0 & 40 & 40 & 20 & 20 & 100.0\% \\
Sol \aot & 19 & 50 & 27 & 4 & 7 & 57.1\% \\
\midrule
Astra \fhp & 0 & 31 & 46 & 23 & 35 & 65.7\% \\
Astra \fhm & 0 & 32 & 44 & 24 & 44 & 54.5\% \\
Astra \rg (native) & 0 & 46 & 31 & 23 & 23 & 100.0\% \\
Astra \aot & 13 & 49 & 31 & 7 & 9 & 77.8\% \\
\midrule
Neon \fhp & 4 & 28 & 42 & 26 & 44 & 59.1\% \\
Neon \fhm & 30 & 13 & 26 & 31 & 48 & 64.6\% \\
Neon \rg (native) & 0 & 26 & 52 & 22 & 22 & 100.0\% \\
\bottomrule
\end{tabular}}
\end{table}

\paragraph{Why minimal shells still fail without a local reaction verifier.}
Decomposing all 100 rank-1 outcomes across the hierarchical \cc checks (\texttt{Solv-0}, \texttt{Solv-1} and \texttt{Solv-2}; Table~\ref{tab:failures}) reveals three general bottlenecks that remain once rigid harnesses are removed.
First, \emph{a familiar reaction may fail the functional-group check}.
Among failing \fh first routes that used only purchasable starting materials, 56 to 67\% had a precedent for every reaction center but failed the functional-group check. Another group on the same molecule may interfere with the intended reaction.
On Neon, this accounted for 26 of 39 such failures with \fhm. The largest group of failures overall on Neon \fhm was the 30 runs that returned no route.
Second, \emph{planners often rank a failing route ahead of a passing one}.
Without a local reaction verifier, every stock-terminated candidate looks feasible to the model, so stronger \fh runs cover 41 to 48\% of targets within ten routes yet often miss at rank 1, placing a passing route first on 80.5\% of covered targets on Sol \fhm (2.4 routes/target), 54.5\% on Astra \fhm (6.2 routes/target) and 59.1\% on Neon \fhp (9.5 routes/target). Because route count and model varied together, we cannot tell how much of that drop comes from choosing among more candidates rather than from differences in how each model ranks routes.
Third, \emph{uncalibrated stopping creates high token variance}.
Without an external stopping rule, verbose models can spend their full budget before writing a route file, causing all 30 \texttt{!S0} failures on Neon \fhm.
Appendix~\ref{app:cases} (with Figure~\ref{fig:case}) illustrates these mechanisms concretely on \texttt{X404-1763-2737} (\aot template rejection and \rg detour) and \texttt{X404-1769-3494} (functional-group self-polymerization in \fh).

\section{Related Work}
\label{sec:related}

Classical synthesis planners pair learned single-step models with tree or graph search, including AiZynthFinder \citep{genheden2020aizynthfinder}, Retro* \citep{chen2020retrostar} and RetroChimera \citep{maziarz2026retrochimera}. To move evaluation beyond patent benchmarks, \citet{zagribelnyy2026chemcensor,zagribelnyy2026ursa} introduced \cc and \ursa-expert-2026 for novel, previously unsynthesized targets.
Recent LLM retrosynthesis systems wrap base models in explicit search trees such as \aot \citep{song2026aotstar}, template-repair loops such as \rg \citep{liao2027retrograft}, evolutionary search \citep{wang2025llmsynplanner} or structured memory \citep{zhu2026retroagent}.
In software engineering, minimal shells can overtake heavy harnesses on frontier models \citep{zeng2026freehand}, while recent audits highlight the need for strict evaluation isolation \citep{starace2025paperbench,wang2026leakage}. We test directly how far a minimal coding shell can replace specialized LLM harnesses in retrosynthesis using the same scoring rules and tracking API spend.

\section{Discussion, Limitations and Conclusion}
\label{sec:discussion}

\paragraph{Implications for scientific agents.}
On Sol and Astra, both \fh shells beat the rigid tree-search harness \aot by 16 to 29 points on \texttt{Solv-2@1} at roughly one quarter the API spend on \ursa-expert-2026. Compared with native \rg on these two models, Python, RDKit and stock lookup alone also give shorter routes and better stereocenter preservation.
The harder problem is deciding which proposed reactions will work.
The \rg verifier accepted 89\% of the \fh routes that failed \cc. Among failing first routes that used only purchasable starting materials, 56 to 67\% failed the functional-group check despite having a precedent for each reaction center. Our API estimates exclude local CPU and GPU time.

At high effort, \fhm found a passing route for 54 of 100 novel targets but ranked one first for only 32. For the other 22 targets, selecting a different submitted route would have sufficed. Testing whether a planner can recognize those routes without access to the evaluator is a natural next step.

\paragraph{Limitations.}
Three limitations affect interpretation.
First, we did not test any routes in the lab. The models may have seen the known clinical candidates and agrochemicals during training.
Second, we varied effort only on Astra and only on the novel targets, with one run per target, planner and setting. On Neon, 52 of 100 \fhm runs reached the \$2.50 cap and 30 returned no route.
Third, we added \rg restarts after observing its lower cost per target. This exploratory comparison asks how much coverage \rg gains with a budget comparable to that of \fhm.

\paragraph{Conclusion.}
On novel drug-like molecules with no published synthesis routes, both \fh variants beat \aot on Sol and Astra at about a quarter of its estimated API cost. On known clinical candidates and agrochemicals, \fhm beat \rg by 16 to 18 points on the first route, although \rg cost less.
One open question is whether these gains carry over to routes tested in the lab.

\section*{Impact Statement}
This paper evaluates multi-step retrosynthesis planning systems on public, benign drug-like benchmark molecules using strictly isolated computational scoring after planning finishes.
Improving synthesis planning can accelerate medicinal chemistry and green process design while carrying standard dual-use considerations shared by all computational chemistry tools.
Our work introduces no new wet-lab automation, synthesis model weights or hazard-specific capabilities, relying solely on publicly available models and benchmarks.

\section*{AI Disclosure Statement}
Large language models are the primary subject of evaluation in this study and were also used by the authors as assistants for writing analysis and plotting scripts and for drafting and editing manuscript prose.
The authors designed the experiments, checked reported numbers and claims against saved run outputs and evaluation logs and take full responsibility for the final manuscript.

\bibliography{references}
\bibliographystyle{icml2027}

\newpage
\appendix
\onecolumn

\section*{\Large Appendix}

\noindent\textbf{Contents:}
Appendix~\ref{app:protocol}: Implementation and Cost Accounting $\cdot$
Appendix~\ref{app:stats}: Full Paired Statistics, Interaction Tests and Auxiliary \cc Metrics $\cdot$
Appendix~\ref{app:neon}: Budget-Cap Analysis and Token Telemetry $\cdot$
Appendix~\ref{app:forward}: Independent Forward Verification Details $\cdot$
Appendix~\ref{app:economy}: RDKit Route Economy Metrics $\cdot$
Appendix~\ref{app:cases}: Worked Chemical Failure Cases and \fh Task Prompt.

\section{Implementation and Cost Accounting}
\label{app:protocol}

We kept each planner's software version fixed. We scored all routes against the same \ursa catalog of 255,436 building blocks. Only planners with tools could look up starting materials during planning.
Every \fh shell call ran inside a network-isolated container with read-only access only to Python, RDKit, the \ursa stock catalog and (in \fhm only) AiZynthFinder's unfiltered USPTO multilayer perceptron expansion policy \citep{genheden2020aizynthfinder}.
In \fhm, the model invokes \texttt{suggest\_step.py} on any intermediate SMILES with an optional \texttt{--top-k} flag.
The policy scores USPTO reaction templates for that molecule and applies the highest-ranked templates to return candidate single-step precursor sets without running tree search or filtering.
No planner had access to \cc, its reaction precedent database or the internet during planning.

\paragraph{Unified token pricing.}
Because API pricing changes over time and differs across billing tiers, we estimate per-target USD spend uniformly from logged input, cached-input, cache-write and output token counts using fixed published list rates so that cost comparisons remain reproducible across planners.
Specifically, per million input, cached-input and output tokens, we apply \$0.10, \$0.01 and \$0.50 for GPT-6-Luna, \$2.00, \$0.10 and \$10.00 for GPT-6.1 Sol, \$8.00, \$0.40 and \$40.00 for GPT-6.3 Astra and \$3.00, \$0.15 and \$15.00 for Gemini 4 Neon.

\section{Full Paired Statistics, Interaction Tests and Auxiliary \cc Metrics}
\label{app:stats}

Tables~\ref{tab:app_stats}, \ref{tab:app_did} and \ref{tab:app_aux} report paired comparisons, capability interactions relative to GPT-6-Luna and auxiliary \cc scores. The paired tests in Table~\ref{tab:app_stats} and the figures use Retro* seed 0, while the main and auxiliary tables average all three seeds for \cc scores. On the known compounds, an RDKit stereochemistry error kept Retro* from returning a route for one target in all three seeds. We counted it as a failure each time.
We use exact two-sided McNemar tests for binary comparisons and paired sign-flip tests for capability interactions (50,000 draws, or an exact test when all nonzero differences have equal size). We compute 95\% percentile intervals from 20,000 paired bootstrap resamples of the targets sorted by ID (seed 20261219).
For \fhm on Sol, 77 first routes passed \texttt{Solv-1} and 33 passed \texttt{Solv-2}. On Astra, the corresponding counts were 68 and 24. On both models, the functional-group check ruled out 44 first routes.

\begin{table}[ht]
\caption{\textbf{Key paired comparisons on \ursa-expert-2026 ($N=100$) and the known compounds ($N=100$).} Positive $\Delta$ favors the left planner. All exact $p$-values are unadjusted.}
\label{tab:app_stats}
\vskip 0.06in
\centering
\scriptsize
\setlength{\tabcolsep}{4.5pt}
\begin{tabular}{@{}llcccc@{}}
\toprule
Model & Comparison (Left vs.\ Right) & Metric & Left / Right (\%) & $\Delta$ [95\% CI] (pp) & Exact $p$ \\
\midrule
GPT-6.1 Sol & \fhm vs.\ \rg (native) & \texttt{Solv-2@1} & 33.0 / 20.0 & $+13.0$ [$+4.0, +22.0$] & 0.0106 \\
GPT-6.1 Sol & \fhp vs.\ \rg (native) & \texttt{Solv-2@1} & 28.0 / 20.0 & $+8.0$ [$-1.0, +17.0$] & 0.1516 \\
GPT-6.1 Sol & \fhm vs.\ \aot & \texttt{Solv-2@1} & 33.0 / 4.0 & $+29.0$ [$+20.0, +38.0$] & $3.0\times 10^{-8}$ \\
GPT-6.1 Sol & \fhm vs.\ Zero-tool & \texttt{Solv-2@1} & 33.0 / 4.0 & $+29.0$ [$+19.0, +39.0$] & $1.3\times 10^{-7}$ \\
GPT-6.1 Sol & \fhm vs.\ \rg (matched \$) & \texttt{Solv-2@10} & 41.0 / 34.0 & $+7.0$ [$-3.0, +17.0$] & 0.2295 \\
GPT-6.1 Sol & \fhp vs.\ \rg (matched \$) & \texttt{Solv-2@10} & 37.0 / 34.0 & $+3.0$ [$-6.0, +12.0$] & 0.6776 \\
\midrule
GPT-6.3 Astra & \fhm vs.\ \rg (native) & \texttt{Solv-2@1} & 24.0 / 23.0 & $+1.0$ [$-7.0, +9.0$] & 1.0000 \\
GPT-6.3 Astra & \fhp vs.\ \rg (native) & \texttt{Solv-2@1} & 23.0 / 23.0 & $0.0$ [$-9.0, +9.0$] & 1.0000 \\
GPT-6.3 Astra & \fhm vs.\ \aot & \texttt{Solv-2@1} & 24.0 / 7.0 & $+17.0$ [$+9.0, +25.0$] & 0.0002 \\
GPT-6.3 Astra & \fhm vs.\ Zero-tool & \texttt{Solv-2@1} & 24.0 / 9.0 & $+15.0$ [$+8.0, +23.0$] & 0.0003 \\
GPT-6.3 Astra & \fhm vs.\ \rg (matched \$) & \texttt{Solv-2@10} & 44.0 / 33.0 & $+11.0$ [$+3.0, +19.0$] & 0.0192 \\
GPT-6.3 Astra & \fhp vs.\ \rg (matched \$) & \texttt{Solv-2@10} & 35.0 / 33.0 & $+2.0$ [$-7.0, +11.0$] & 0.8318 \\
\midrule
Gemini 4 Neon & \fhm vs.\ \rg (native) & \texttt{Solv-2@1} & 31.0 / 22.0 & $+9.0$ [$+1.0, +17.0$] & 0.0636 \\
Gemini 4 Neon & \fhp vs.\ \rg (native) & \texttt{Solv-2@1} & 26.0 / 22.0 & $+4.0$ [$-5.0, +13.0$] & 0.5235 \\
Gemini 4 Neon & \fhm vs.\ \rg (native) & \texttt{Solv-2@10} & 48.0 / 22.0 & $+26.0$ [$+16.0, +36.0$] & $2.6\times 10^{-6}$ \\
Gemini 4 Neon & \fhm vs.\ \rg (matched \$) & \texttt{Solv-2@10} & 48.0 / 37.0 & $+11.0$ [$+1.0, +21.0$] & 0.0433 \\
Gemini 4 Neon & \fhp vs.\ \rg (matched \$) & \texttt{Solv-2@10} & 44.0 / 37.0 & $+7.0$ [$-2.0, +16.0$] & 0.1892 \\
\midrule
vs.\ Classical & Sol \fhm vs.\ Retro* & \texttt{Solv-2@1} & 33.0 / 26.0 & $+7.0$ [$-4.0, +18.0$] & 0.2649 \\
vs.\ Classical & Neon \fhm vs.\ Retro* & \texttt{Solv-2@10} & 48.0 / 45.0 & $+3.0$ [$-8.0, +14.0$] & 0.6776 \\
\midrule
Known compounds & Sol \fhm vs.\ \rg (native) & \texttt{Solv-2@1} & 39.0 / 23.0 & $+16.0$ [$+8.0, +25.0$] & 0.0004 \\
Known compounds & Sol \fhp vs.\ \rg (native) & \texttt{Solv-2@1} & 30.0 / 23.0 & $+7.0$ [$-2.0, +16.0$] & 0.1893 \\
Known compounds & Astra \fhm vs.\ \rg (native) & \texttt{Solv-2@1} & 38.0 / 20.0 & $+18.0$ [$+9.0, +27.0$] & 0.0003 \\
Known compounds & Astra \fhp vs.\ \rg (native) & \texttt{Solv-2@1} & 33.0 / 20.0 & $+13.0$ [$+5.0, +22.0$] & 0.0072 \\
Pooled ($N=200$) & Sol \fhm vs.\ \rg (native) & \texttt{Solv-2@1} & 36.0 / 21.5 & $+14.5$ [$+8.5, +20.5$] & $9.0\times 10^{-6}$ \\
Pooled ($N=200$) & Astra \fhm vs.\ \rg (native) & \texttt{Solv-2@1} & 31.0 / 21.5 & $+9.5$ [$+3.5, +15.5$] & 0.0034 \\
\bottomrule
\end{tabular}
\end{table}

\begin{table}[ht]
\caption{\textbf{How the gap between planners changes from Luna to a stronger model.} The difference in differences (DiD) is the gap on the stronger model minus the gap on Luna. A reversal requires opposite signs and $p<0.05$. The table shows unadjusted $p$-values. After Holm correction across these six rows, \fhp versus \aot gives $p=0.00012$ on Sol and $p=0.00380$ on Astra.}
\label{tab:app_did}
\vskip 0.06in
\centering
\scriptsize
\setlength{\tabcolsep}{4.5pt}
\begin{tabular}{@{}llccccc@{}}
\toprule
Strong Model & Contrast & Metric & Strong $\Delta$ & Weak $\Delta$ & DiD [95\% CI] (pp) & $p$-value \\
\midrule
GPT-6.1 Sol & \fhp vs.\ \aot & \texttt{Solv-2@1} & $+24.0$ & $-2.0$ & $+26.0$ [$+17.0, +36.0$] & $2.0\times 10^{-5}$ \\
GPT-6.3 Astra & \fhp vs.\ \aot & \texttt{Solv-2@1} & $+16.0$ & $-2.0$ & $+18.0$ [$+9.0, +28.0$] & 0.0008 \\
GPT-6.1 Sol & \fhm vs.\ \rg (native) & \texttt{Solv-2@1} & $+13.0$ & $-1.0$ & $+14.0$ [$+5.0, +24.0$] & 0.0086 \\
GPT-6.3 Astra & \fhm vs.\ \rg (native) & \texttt{Solv-2@1} & $+1.0$ & $-1.0$ & $+2.0$ [$-6.0, +10.0$] & 0.8145 \\
Gemini 4 Neon & \fhm vs.\ \rg (native) & \texttt{Solv-2@1} & $+9.0$ & $-1.0$ & $+10.0$ [$+1.0, +19.0$] & 0.0639 \\
GPT-6.3 Astra & \fhp vs.\ \rg (native) & \texttt{Solv-2@10} & $+12.0$ & $-3.0$ & $+15.0$ [$+5.0, +25.0$] & 0.0059 \\
\bottomrule
\end{tabular}
\end{table}

\begin{table}[ht]
\caption{\textbf{Intermediate \texttt{Solv-1} (\%) and continuous \texttt{CC*} plausibility scores on \ursa-expert-2026 ($N=100$).} Classical multi-seed rows report the 3-seed mean.}
\label{tab:app_aux}
\vskip 0.06in
\centering
\scriptsize
\setlength{\tabcolsep}{5.0pt}
\begin{tabular}{@{}llcccc@{}}
\toprule
Model / Group & Arm & \texttt{Solv-1@1} & \texttt{CC*@1} & \texttt{Solv-1@10} & \texttt{CC*@10} \\
\midrule
Classical & RetroChimera-Retro* (Pistachio, 3 seeds) & 61.7 & 1.546 & 85.7 & 1.811 \\
Classical & RetroChimera-MCTS (Pistachio, 3 seeds) & 57.0 & 1.545 & 73.7 & 1.652 \\
Classical & RetroChimera-MCTS (USPTO, 3 seeds) & 54.7 & 1.502 & 75.7 & 1.671 \\
Classical & AiZynthFinder-MCTS (unfiltered, 3 seeds) & 49.7 & 1.301 & 60.3 & 1.636 \\
\midrule
GPT-6-Luna & Zero-tool LLM & 1.0 & 0.917 & 6.0 & 1.085 \\
GPT-6-Luna & \aot (native) & 24.0 & 0.615 & 24.0 & 0.663 \\
GPT-6-Luna & \rg (native) & 8.0 & 1.141 & 8.0 & 1.141 \\
GPT-6-Luna & \fhp & 6.0 & 0.788 & 6.0 & 0.788 \\
GPT-6-Luna & \fhm & 5.0 & 0.896 & 6.0 & 1.060 \\
\midrule
GPT-6.1 Sol & Zero-tool LLM & 16.0 & 1.479 & 56.0 & 1.829 \\
GPT-6.1 Sol & \aot (native) & 31.0 & 0.925 & 35.0 & 1.078 \\
GPT-6.1 Sol & \rg (native) & 60.0 & 1.546 & 60.0 & 1.546 \\
GPT-6.1 Sol & \rg (cost-matched) & 60.0 & 1.546 & 71.0 & 1.701 \\
GPT-6.1 Sol & \fhp & 68.0 & 1.376 & 74.0 & 1.464 \\
GPT-6.1 Sol & \fhm & 77.0 & 1.434 & 80.0 & 1.574 \\
\midrule
GPT-6.3 Astra & Zero-tool LLM & 22.0 & 1.613 & 59.0 & 1.722 \\
GPT-6.3 Astra & \aot (native) & 38.0 & 0.948 & 40.0 & 1.043 \\
GPT-6.3 Astra & \rg (native) & 54.0 & 1.598 & 54.0 & 1.598 \\
GPT-6.3 Astra & \rg (cost-matched) & 54.0 & 1.598 & 77.0 & 1.804 \\
GPT-6.3 Astra & \fhp & 69.0 & 1.329 & 83.0 & 1.566 \\
GPT-6.3 Astra & \fhm & 68.0 & 1.375 & 86.0 & 1.595 \\
\midrule
Gemini 4 Neon & \rg (native) & 74.0 & 1.665 & 74.0 & 1.665 \\
Gemini 4 Neon & \rg (cost-matched) & 74.0 & 1.665 & 81.0 & 1.945 \\
Gemini 4 Neon & \fhp & 68.0 & 1.363 & 89.0 & 1.687 \\
Gemini 4 Neon & \fhm & 57.0 & 1.527 & 68.0 & 1.823 \\
\bottomrule
\end{tabular}
\end{table}

\subsection{Reasoning effort on Astra}
\label{app:effort}

We repeated the analysis on the 100 novel targets at low and high reasoning effort with GPT-6.3 Astra and reused the original medium runs (Table~\ref{tab:effort}). Each planner ran once per target and setting with the same prompts, tools and limits as in its medium run. No run reached the \$3.50 spending limit or the 20-minute time limit. We paired results by target and calculated exploratory 95\% percentile intervals over 20,000 bootstrap samples of the 100 targets, without adjustment for multiple comparisons.

\begin{table}[ht]
\centering
\caption{\textbf{Astra reasoning effort on \ursa-expert-2026.} Scores are percentages. Reasoning tokens, wall time and estimated API cost are means per target. Native \rg returns one route per run.}
\label{tab:effort}
\small
\begin{tabular}{@{}llrrrrr@{}}
\toprule
Planner & Effort & \texttt{Solv-2@1} & \texttt{Solv-2@10} & Reasoning tokens & Time (s) & API cost \\
\midrule
\fhp & low & 22 & 35 & 119 & 61 & \$0.147 \\
\fhp & medium & 23 & 35 & 440 & 91 & \$0.235 \\
\fhp & high & 26 & 41 & 4400 & 265 & \$0.681 \\
\midrule
\fhm & low & 27 & 38 & 114 & 67 & \$0.153 \\
\fhm & medium & 24 & 44 & 351 & 90 & \$0.244 \\
\fhm & high & 32 & 54 & 4057 & 282 & \$0.805 \\
\midrule
\rg (native) & low & 20 & -- & 147 & 26 & \$0.070 \\
\rg (native) & medium & 23 & -- & 274 & 28 & \$0.071 \\
\rg (native) & high & 25 & -- & 1992 & 63 & \$0.132 \\
\bottomrule
\end{tabular}
\end{table}

\paragraph{First-route plausibility.}
From low to high effort, \texttt{Solv-2@1} rose by 5 percentage points for both \fhm and \rg and by 4 points for \fhp. The lead of \fhm over \rg was 7 points at both settings. The estimated change in that lead was 0 points (95\% interval $-12$ to $+12$).

\paragraph{Coverage within ten routes.}
Of the targets where low and high effort differed for \fhm, 22 passed only at high effort and 6 only at low effort. The net gain was 16 points (95\% interval $+6$ to $+26$). The corresponding gain for \fhp was 6 points ($-3$ to $+15$). The difference between these gains was 10 points ($-2$ to $+22$), leaving uncertainty about whether the predictor changes the effect of reasoning effort. Estimated API cost for \fhm increased by a factor of 5.3 from low to high effort.

\paragraph{Comparison with classical search.}
For each novel target, we compared the single high-effort \fhm result with the fraction of the three Retro* runs that passed. Averaged over targets, \fhm led by 6.0 percentage points at \texttt{@1} (95\% interval $-3.0$ to $+15.0$) and 9.3 points at \texttt{@10} ($+0.3$ to $+18.3$). We resampled targets and kept the same three seeds throughout.

\section{Budget-Cap Analysis and Token Telemetry}
\label{app:neon}

Table~\ref{tab:app_tel} reports mean LLM calls, bash calls, total tokens, wall time and stopping reasons for the main medium-effort comparison on \ursa-expert-2026.
On Neon, 52 of the 100 \fhm runs reached the \$2.50 limit. Of these, 30 ended without a route and counted as failures. The other 22 saved at least one route before stopping. Five of those 22 passed on their first route and 13 passed within ten routes.
Of the 48 runs that finished within budget, 26 passed on the first route and 35 within ten routes.
With \fhp, eight runs reached the limit and four of these returned no route. Among the 92 runs that finished within budget, 26 passed on the first route and 43 within ten routes.

\begin{table}[ht]
\caption{\textbf{Compute telemetry and stopping breakdown on \ursa-expert-2026 ($N=100$).}}
\label{tab:app_tel}
\vskip 0.06in
\centering
\scriptsize
\setlength{\tabcolsep}{4.5pt}
\begin{tabular}{@{}llcccccc@{}}
\toprule
Model & Arm & Calls/tgt & Bash/tgt & Tokens/tgt & Wall (s) & \$/tgt & Non-normal stops (/100) \\
\midrule
GPT-6-Luna & Zero-tool & 10.0 & 0.0 & 17.8k & 250.5 & \$0.007 & 0 \\
GPT-6-Luna & \fhp & 8.9 & 7.9 & 38.3k & 52.8 & \$0.002 & 0 \\
GPT-6-Luna & \fhm & 10.4 & 9.6 & 53.4k & 52.9 & \$0.002 & 0 \\
GPT-6-Luna & \rg (native) & 8.8 & 0.0 & 54.0k & 169.1 & \$0.008 & 4 wall-cap \\
GPT-6-Luna & \aot & 11.3 & 0.0 & 50.0k & 409.0 & \$0.010 & 27 wall-cap \\
\midrule
GPT-6.1 Sol & Zero-tool & 10.0 & 0.0 & 26.9k & 365.2 & \$0.233 & 0 \\
GPT-6.1 Sol & \fhp & 7.7 & 6.7 & 63.0k & 73.6 & \$0.073 & 0 \\
GPT-6.1 Sol & \fhm & 9.1 & 10.9 & 76.3k & 68.1 & \$0.072 & 0 \\
GPT-6.1 Sol & \rg (native) & 2.4 & 0.0 & 9.2k & 43.5 & \$0.037 & 0 \\
GPT-6.1 Sol & \rg (matched) & 4.8 & 0.0 & 17.4k & 89.4 & \$0.072 & 1 budget-cap \\
GPT-6.1 Sol & \aot & 16.6 & 0.0 & 75.4k & 482.8 & \$0.281 & 19 wall-cap \\
\midrule
GPT-6.3 Astra & Zero-tool & 10.0 & 0.0 & 18.6k & 305.8 & \$0.602 & 0 \\
GPT-6.3 Astra & \fhp & 8.3 & 7.3 & 37.0k & 91.3 & \$0.235 & 0 \\
GPT-6.3 Astra & \fhm & 8.7 & 7.7 & 44.3k & 90.4 & \$0.244 & 0 \\
GPT-6.3 Astra & \rg (native) & 1.8 & 0.0 & 4.3k & 28.2 & \$0.071 & 0 \\
GPT-6.3 Astra & \rg (matched) & 6.0 & 0.0 & 14.9k & 95.7 & \$0.244 & 1 budget-cap \\
GPT-6.3 Astra & \aot & 8.8 & 0.0 & 47.7k & 518.3 & \$0.950 & 13 wall-cap \\
\midrule
Gemini 4 Neon & \fhp & 10.8 & 9.6 & 378.0k & 389.1 & \$1.777 & 8 cost-cap (4 empty) \\
Gemini 4 Neon & \fhm & 13.4 & 12.6 & 580.3k & 416.7 & \$2.373 & 52 cost-cap (30 empty) \\
Gemini 4 Neon & \rg (native) & 1.6 & 0.0 & 44.7k & 121.5 & \$0.350 & 0 \\
Gemini 4 Neon & \rg (matched) & 11.9 & 0.0 & 224.8k & 1160.8 & \$2.307 & 46 wall-cap, 17 cost-cap \\
\bottomrule
\end{tabular}
\end{table}

\section{Independent Forward Verification Details}
\label{app:forward}

Table~\ref{tab:app_fwd} reports step-level and all-step per-target recovery for both independent forward predictors (RetroChimera-forward and ReactionT5v2-forward) across rank-1 routes on \ursa-expert-2026 and the Hard190 literature reference set.
Zero-tool prompting scores relatively high on ReactionT5v2 all-step recovery despite failing \texttt{Solv-0} on 72 to 74\% of targets because zero-tool routes often terminate in unpurchasable large intermediates close to the target, shortening step chains.
Among stock-terminated systems, \fhm and \fhp consistently outperform \rg and \aot on both forward models.

\begin{table}[ht]
\caption{\textbf{Independent forward verification on rank-1 routes (\ursa-expert-2026, $N=100$ targets).}}
\label{tab:app_fwd}
\vskip 0.06in
\centering
\scriptsize
\setlength{\tabcolsep}{4.5pt}
\begin{tabular}{@{}lcccccc@{}}
\toprule
 & \multicolumn{3}{c}{RetroChimera-forward (\%)} & \multicolumn{3}{c}{ReactionT5v2-forward (\%)} \\
\cmidrule(lr){2-4} \cmidrule(lr){5-7}
System & Step @1 & All-step @1 & All-step @5 & Step @1 & All-step @1 & All-step @5 \\
\midrule
Hard190 literature ($N=190$) & 77.2 & 23.2 & 52.6 & 63.2 & 14.2 & 28.9 \\
RetroChimera-Retro* (seed 0) & 80.5 & 24.0 & 74.0 & 65.0 & 11.0 & 29.0 \\
\midrule
Sol \fhm & 79.3 & 32.0 & 63.0 & 70.8 & 15.0 & 42.0 \\
Sol \fhp & 75.7 & 26.0 & 54.0 & 67.6 & 11.0 & 37.0 \\
Sol \rg (native) & 72.6 & 18.0 & 56.0 & 63.9 & 7.0 & 27.0 \\
Sol \aot & 48.8 & 7.0 & 18.0 & 39.1 & 5.0 & 6.0 \\
Sol Zero-tool (28\% \texttt{Solv-0}) & 62.8 & 17.0 & 35.0 & 72.1 & 15.0 & 41.0 \\
\midrule
Astra \fhm & 80.4 & 32.0 & 74.0 & 69.3 & 14.0 & 43.0 \\
Astra \fhp & 79.2 & 29.0 & 71.0 & 68.6 & 15.0 & 40.0 \\
Astra \rg (native) & 75.9 & 22.0 & 53.0 & 64.3 & 7.0 & 31.0 \\
Astra \aot & 51.8 & 9.0 & 21.0 & 44.5 & 8.0 & 14.0 \\
Astra Zero-tool (26\% \texttt{Solv-0}) & 56.1 & 10.0 & 20.0 & 76.2 & 20.0 & 47.0 \\
\midrule
Neon \fhm (70 routes) & 84.5 & 28.0 & 61.0 & 73.1 & 11.0 & 31.0 \\
Neon \fhp (96 routes) & 80.3 & 32.0 & 66.0 & 68.6 & 14.0 & 42.0 \\
Neon \rg (native) & 79.9 & 22.0 & 60.0 & 67.6 & 9.0 & 34.0 \\
\bottomrule
\end{tabular}
\end{table}

\section{RDKit Route Economy Metrics}
\label{app:economy}

Table~\ref{tab:app_econ} reports structural route-economy diagnostics over all consistent rank-1 routes, namely step count, longest linear sequence (LLS), convergence ratio (steps divided by LLS) and local tetrahedral stereocenter preservation.
Across all three capable models, both \fh variants average 1.6 to 2.0 fewer steps than \rg across valid first routes. They also preserve more shared stereocenters on Sol and Astra, whereas Neon sits at 99.5\% for \fhp, 99.6\% for \rg and 100.0\% for \fhm.

\begin{table}[ht]
\caption{\textbf{RDKit rank-1 route economy across capable models on \ursa-expert-2026.}}
\label{tab:app_econ}
\vskip 0.06in
\centering
\scriptsize
\setlength{\tabcolsep}{4.5pt}
\begin{tabular}{@{}llccccc@{}}
\toprule
Model & Arm & Valid rts & Mean steps (all / \texttt{Solv-2}) & Mean LLS & Conv. & Stereo ret.\ (\%) \\
\midrule
GPT-6.1 Sol & \fhp & 100 & 6.01 / 5.21 & 5.23 & 1.17 & 99.5 \\
GPT-6.1 Sol & \fhm & 100 & 6.09 / 5.03 & 5.24 & 1.17 & 100.0 \\
GPT-6.1 Sol & \rg (native) & 100 & 7.71 / 4.95 & 6.10 & 1.27 & 96.6 \\
\midrule
GPT-6.3 Astra & \fhp & 100 & 5.77 / 4.96 & 4.90 & 1.19 & 100.0 \\
GPT-6.3 Astra & \fhm & 100 & 5.67 / 4.50 & 4.95 & 1.16 & 98.9 \\
GPT-6.3 Astra & \rg (native) & 100 & 7.40 / 5.83 & 5.96 & 1.25 & 94.9 \\
\midrule
Gemini 4 Neon & \fhp & 96 & 5.71 / 4.77 & 4.94 & 1.17 & 99.5 \\
Gemini 4 Neon & \fhm & 70 & 5.36 / 4.74 & 4.57 & 1.19 & 100.0 \\
Gemini 4 Neon & \rg (native) & 100 & 7.31 / 5.77 & 5.92 & 1.25 & 99.6 \\
\bottomrule
\end{tabular}
\end{table}

\section{Worked Chemical Failure Cases and \fh Task Prompt}
\label{app:cases}

\begin{figure}[ht]
\centering
\includegraphics[width=0.75\textwidth]{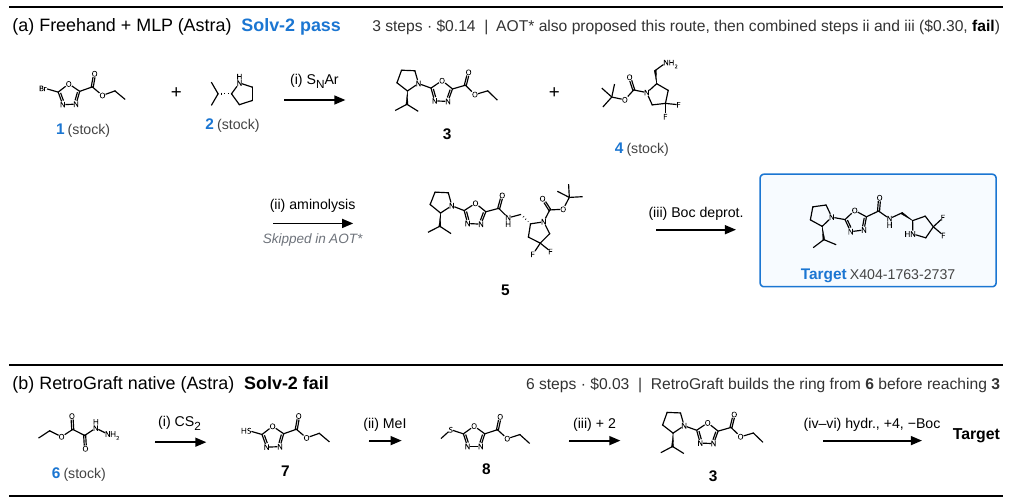}
\caption{\textbf{Worked chemical illustration of opposite harness failures on \ursa-expert-2026 target \texttt{X404-1763-2737} (GPT-6.3 Astra).}
(a) \fhm solves the target in three steps (\$0.14, \texttt{Solv-2} pass), combining $\text{S}_\text{N}\text{Ar}$ on commercial bromo-oxadiazole ester \textbf{1} with chiral pyrrolidine \textbf{2}, ester aminolysis with Boc-protected amine \textbf{4} and Boc removal. \aot proposed this exact sequence on iteration 2, skipped Step~(ii) during template validation and combined Steps~(ii) and (iii) into an invalid two-step route (\$0.30, fail).
(b) Native \rg (\$0.03, fail) built the oxadiazole ring from hydrazide \textbf{6} via $\text{CS}_2$ and MeI before reaching ester \textbf{3}, failing \cc plausibility on ring closure Step~(i) and unoxidized methyl thioether displacement Step~(iii).}
\label{fig:case}
\end{figure}

Figure~\ref{fig:case} and the two cases below illustrate the general failure modes quantified in Section~\ref{sec:mechanism} on concrete molecules from \ursa-expert-2026 under GPT-6.3 Astra.

\paragraph{Harness failure illustration (\texttt{X404-1763-2737}, GPT-6.3 Astra).}
Figure~\ref{fig:case} shows both specialized-harness failure modes on a single oxadiazole target.
\fhm (and \fhp in four steps) locates commercial bromo-oxadiazole ester \textbf{1} and completes a passing three-step route.
\aot proposed the exact same passing three-step route on iteration 2 (all leaves in stock, \texttt{Solv-2} pass), yet its template validator accepted only 2 of the 3 steps after failing to match Step~(ii) cleanly in its USPTO template dictionary.
Because \aot's validation loop cascades skipped or rewritten intermediates into the next step, rejecting the intermediate step collapsed the plan into a chemically invalid two-step sequence attempting direct amide coupling and Boc cleavage simultaneously from ester \textbf{3} and Boc-protected amine \textbf{4}.
Meanwhile, native \rg bypassed commercial core \textbf{1} for a six-step $\text{CS}_2$/MeI detour whose template-accepted ring closure (Step~i) and unoxidized methyl thioether displacement (Step~iii) both failed \cc plausibility.

\paragraph{Functional-group incompatibility in \fh (\texttt{X404-1769-3494}, GPT-6.3 Astra).}
On the amino-indole sulfonamide target \texttt{CN(C)c1c(Nc2ccc(S(=O)(=O)N3CCC(F)CC3)cc2)[nH]c2ccccc12}, both \fhp (\$0.29) and \fhm (\$0.30) failed \texttt{Solv-2@1} despite terminating in stock.
Both shells attempted direct sulfonamide coupling between 4-fluoropiperidine and unprotected 4-aminobenzenesulfonyl chloride.
Because 4-aminobenzenesulfonyl chloride carries both a nucleophilic amine and an electrophilic sulfonyl chloride on the same molecule, it reacts rapidly with itself to form insoluble poly($p$-benzenesulfonamide) polymer rather than coupling selectively with 4-fluoropiperidine to yield the desired monomeric intermediate \citep{contreras1980poly}.
Native \rg (\$0.06) avoided this selectivity trap and passed \texttt{Solv-2@1} in five steps by masking the aniline as 4-nitrobenzenesulfonyl chloride during sulfonamide formation, reducing the nitro group cleanly afterward and installing the resulting aniline onto a 2-chloro-3-(dimethylamino)indole intermediate.

\paragraph{\fh task prompt.}
We pair the default system prompt from \citet{zeng2026freehand} (with no chemistry instructions) with the \fhp task prompt below, substituting the target molecule for \texttt{<SMILES>}. For \fhm, we insert one extra line right after the stock-lookup line.
\begin{scriptsize}
\begin{verbatim}
Propose retrosynthetic routes for the target SMILES <SMILES>
Each route should end in purchasable building blocks from the local stock.

The working directory is /workspace. Python with RDKit is available.
check_stock.py SMILES [SMILES ...] queries /opt/stock/ursa_bbs.sqlite.

Write /workspace/routes.json in this format using SMILES for all molecules:
{"routes": [{"steps": [{"product": "...", "reactants": ["..."]}], "notes": "..."}]}
Submit up to 10 routes ordered best-first. Rank 1 is your nominated best route.
Optional intermediate candidate files can go in /workspace/candidates/.
\end{verbatim}
\end{scriptsize}
\noindent Extra line for \fhm
\begin{scriptsize}
\begin{verbatim}
suggest_step.py SMILES [--top-k K] suggests single-step precursors.
\end{verbatim}
\end{scriptsize}

\end{document}